\documentclass{article}
\usepackage{spconf,amsmath,graphicx}
\usepackage{booktabs,multirow,makecell}
\usepackage[shortcuts]{extdash}
\usepackage{microtype}  
\usepackage{enumitem}
\usepackage{url}
\usepackage{adjustbox}
\let\oldthebibliography\thebibliography
\renewcommand{\thebibliography}[1]{\oldthebibliography{#1}\footnotesize\setlength{\itemsep}{0pt}\setlength{\parskip}{0pt}}
\setlist{nosep, leftmargin=14pt}

\makeatletter
\renewcommand\section{\@ifstar{\tight@secS}{\tight@sec}}
\newcommand\tight@secbase{\@startsection{section}{1}{\z@}{-7pt \@plus -2pt \@minus -1pt}{3pt \@plus 1pt}{\centering\normalfont\normalsize\bfseries}}
\newcommand\tight@sec[1]{\tight@secbase{\MakeUppercase{#1}}}
\newcommand\tight@secS[1]{\tight@secbase*{\MakeUppercase{#1}}}
\renewcommand\subsection{\@startsection{subsection}{2}{\z@}{-5pt \@plus -2pt \@minus -1pt}{2pt \@plus 1pt}{\normalfont\normalsize\bfseries}}
\makeatother
\newcommand{\sd}[1]{{\scriptsize$\pm$#1}}

\title{Do Foundation Encoders Reduce Annotation Needed for Organelle Segmentation in Volume EM?}

\name{Zewen Zhuo\textsuperscript{*}, Alejandra Sierra, Jussi Tohka\textsuperscript{*}\thanks{
*Corresponding authors: zewen.zhuo@uef.fi, jussi.tohka@uef.fi.}}
\address{A.I. Virtanen Institute for Molecular Sciences, University of Eastern Finland, Kuopio, Finland}

\begin{document}
\maketitle

\begin{abstract}
Volume electron microscopy (vEM) resolves organelles across whole cells but requires extensive slice-level segmentation. Although foundation encoders may reduce annotation requirements, previous EM studies focused mainly on mitochondria, used either full annotations or untrained models with sparse prompts, and lacked comparisons with networks trained from scratch on identical data. We address these gaps by comparing the ViT-Large encoders of DINOv3, SAM and $\mu$SAM, frozen or adapted with low-rank adaptation (LoRA), with nnU-Net trained from scratch for segmenting mitochondria, insulin granules and the Golgi apparatus in FIB-SEM volumes of pancreatic $\beta$ cells. We trained all models without augmentation on the same 5\%, 25\% or 100\% of the training slices. Mitochondria were segmented well with 5\% of the slices, and the models differed mainly on the Golgi. Frozen encoders performed worse than nnU-Net at 5\% and 25\%. LoRA-adapted DINOv3 matched nnU-Net at 5\% with much less variation across seeds, and at 25\% it came close to nnU-Net trained on all slices. Code and all slice subsets will be available at \url{https://github.com/ZE-WEN/foundation_encoders4EM} upon acceptance.
\end{abstract}


\section{Introduction}
\label{sec:intro}

Volume electron microscopy (vEM) images cells and tissues in three dimensions (3D) at nanometer resolution \cite{peddie2022volume}. Focused ion beam and serial block-face scanning electron microscopy (FIB-SEM and SBF-SEM) resolve single organelles throughout a whole cell, enabling quantification of their number, size, shape and contacts. Whole-cell FIB-SEM of mouse pancreatic $\beta$ cells, for instance, mapped how microtubules associate with insulin secretory granules and the Golgi apparatus, and showed that high glucose remodels the microtubule network \cite{muller20203d}. Such quantification requires dense segmentation, but a single cell can span about a thousand slices in a vEM volume, far too many to annotate manually \cite{muller20203d,aswath2023segmentation}.

Early automatic segmentation methods classified pixels \cite{sommer2011ilastik} or supervoxels \cite{lucchi2011supervoxel} based on engineered features. More recently, a convolutional neural network (CNN) won the 2012 ISBI challenge on neuronal membrane segmentation in EM \cite{ciresan2012deep}, and the U-Net became the standard architecture for biomedical image segmentation \cite{ronneberger2015u}.  Networks trained on FIB-SEM volumes can now segment up to 35 organelle classes in whole cells \cite{heinrich2021whole}. Moreover, nnU-Net automates the design of such networks by deriving the architecture and training settings of a U-Net from each new dataset \cite{isensee2021nnu}. These networks, however, learn from dense annotations of the target data. For each new tissue or organelle, a lab has to annotate new slices, making annotation, not network design, the main cost.

To reduce the annotation budget, the number of slices a lab must annotate to reach a given segmentation quality, an encoder can be pretrained once on a large image collection and then reused with few annotations. In EM, a CNN encoder pretrained by self-supervision on CEM500K, about 500,000 unlabeled cellular EM images, transferred well to new segmentation tasks \cite{conrad2021cem500k}. Pretraining has since been scaled up with vision transformers (ViTs), which gain more from large datasets than CNNs \cite{dosovitskiy2020image} and form the backbone of current foundation models. Two families of such models are currently widely used in EM. The first family builds on the Segment Anything Model (SAM) trained with over one billion masks from natural images \cite{kirillov2023segment}. Segment Anything for Microscopy ($\mu$SAM) fine-tuned SAM on microscopy data and provided an EM model for mitochondria and nuclei \cite{archit2025segment}. SAM-based models have also been adapted to segment mitochondria, glia, and synapses consistently across 3D stacks of neural EM \cite{shah2025sam4em} and dendrites in SBF-SEM \cite{zhuo2025segment,zhuo2026fully}. The second family learns from images alone, without annotations. DINOv3 learned dense features from about 1.7 billion web images \cite{simeoni2025dinov3}, and EM-DINO trained DINOv2 on about five million EM images \cite{he2025unifying}. We call the image encoders of these models foundation encoders. They differ in the images used for pretraining and in whether pretraining used masks. Therefore, it is unclear which of them transfers best to EM organelles when only a few slices are annotated.

Only a few recent studies have tested how well foundation encoders transfer to EM segmentation. DINOSim segments EM structures without training by matching frozen DINOv2 features to a few reference points \cite{gonzalez2025dinosim}. A benchmark of DINOv3 on medical images reported that its features degrade in specialized modalities such as EM \cite{liu2025does}. Closest to our work, Fuster-Barcel\'{o} and Uhlmann compared natural-image backbones, including DINOv3, for mitochondria segmentation \cite{fuster2026vision}. In their study, low-rank
adaptation (LoRA) \cite{hu2021lora} improved on a frozen backbone, but U-Nets trained end to end remained the strongest. These studies used all available annotations or only a few reference points without training, focused mainly on mitochondria, and did not compare with a network trained from scratch on the same few slices. They cannot show whether, or by how much, a foundation encoder reduces the annotation budget. The answer may also depend on the organelle, since mitochondria are large and compact, whereas the Golgi apparatus consists of thin stacked cisternae that occupy only a small fraction of the volume.

We test whether foundation encoders reduce the annotation budget for mitochondria, insulin secretory granules, and the Golgi apparatus in whole-cell FIB-SEM volumes of mouse pancreatic $\beta$ cells \cite{muller20203d}. We compare the ViT-Large (ViT-L) encoders of DINOv3, SAM and $\mu$SAM, each kept frozen or adapted with LoRA, with nnU-Net trained from scratch. All encoders share the same decoder and token size (Fig.~\ref{fig:schematic}), and all models are trained with annotation budgets of 5, 25 and 100\% of the training slices (23, 108 and 426 slices), using the same slices for every model. We ask three questions. (Q1) How does segmentation quality change with the annotation budget, and does this change differ between organelles? (Q2) At which budgets does LoRA adaptation improve on a frozen encoder? (Q3) Does a pretrained encoder outperform nnU-Net trained on the same slices?

\section{Materials and Methods}
\label{sec:methods}

\subsection{Datasets}

BetaSeg \cite{muller20203d} contains FIB-SEM volumes of seven primary mouse pancreatic $\beta$ cells, four from a high-glucose and three from a low-glucose condition, binned to 16\,nm isotropic voxels. Each volume is centered on one $\beta$ cell and has 853 to 1097 slices of 725--1082 $\times$ 545--758 pixels. Only the central cell is annotated, so we use its filled plasma-membrane mask as the region of interest (ROI), which covers 32--43\% of each volume, and compute all losses and metrics inside it. Within the ROI, we segment mitochondria, insulin secretory granules and the Golgi apparatus, whose masks were generated semi-automatically with classifiers trained on a few manually curated crops \cite{muller20203d}. The Golgi occupies only 0.3--1.0\% of the voxels. We merge the three masks into one label map, in which the Golgi takes precedence over granules and granules over mitochondria where they overlap. We use high\_c1, high\_c2, low\_c1 and low\_c2 for training, high\_c3 for validation, and high\_c4 and low\_c3, one per condition, for testing.

Lucchi++ \cite{lucchi2011supervoxel,casser2020fast} is a FIB-SEM volume of the CA1 region of the mouse hippocampus with 5\,nm isotropic voxels, split into training and test stacks of 165 slices of $1024 \times 768$ pixels, with corrected mitochondria masks \cite{casser2020fast}. We use it only to verify our pipeline against a published result (Sec.~\ref{sec:lucchi}), and not in the main experiments.

\subsection{Foundation encoders and input protocol}

We compare the ViT-L image encoders of DINOv3 \cite{simeoni2025dinov3}, SAM \cite{kirillov2023segment} and $\mu$SAM \cite{archit2025segment}. We use the DINOv3 ViT-L/16 distilled on the LVD-1689M web images and the $\mu$SAM model fine-tuned for EM organelles. In all three encoders, a token covers $16 \times 16$ input pixels, and the $1024 \times 1024$ input expected by SAM yields a $64 \times 64$ token grid. To compare the encoders at the same physical scale, we fix the token size to 128\,nm, which corresponds to an input pixel size of 8\,nm. BetaSeg crops of $512 \times 512$ pixels at 16\,nm are upsampled bilinearly by a factor of two, and Lucchi++ slices are resampled from 5 to 8\,nm ($640 \times 480$ pixels). Grayscale images are replicated to three channels and normalized with the pretraining statistics of each encoder, after which Lucchi++ slices are zero-padded to $1024 \times 1024$. We use the 1024-dimensional tokens of the last transformer block, after the final layer normalization for DINOv3 and before the convolutional neck for SAM and $\mu$SAM. We do not include EM-DINO \cite{he2025unifying}, because it uses $14 \times 14$ instead of $16 \times 16$ patches and would need a different input protocol.

\subsection{Clustering of frozen features}
\label{sec:probe}

\begin{figure}[t]
  \centering
  \includegraphics[width=\columnwidth]{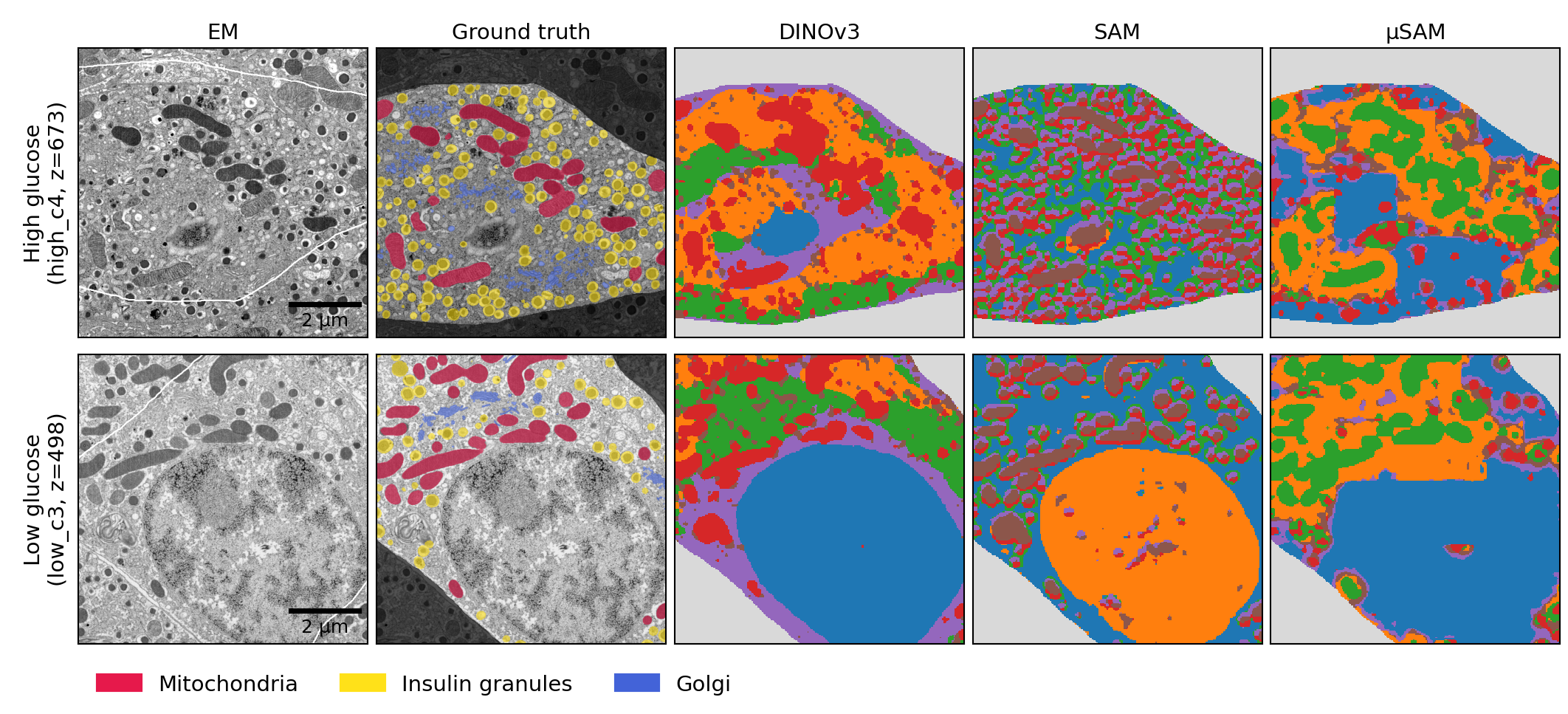}
  \caption{K-means clusters ($K = 6$, Sec.~\ref{sec:probe}) of frozen tokens on one crop per test cell. The legend applies to the ground truth only, and cluster colors are arbitrary. Gray marks the area outside the annotated cell.}
  \label{fig:kmeans}
\end{figure}

To show what each encoder represents before any training, we fit cosine K-means with $K = 6$ on 100{,}000 of its frozen tokens, sampled without labels inside the ROI from 64 random $512 \times 512$ crops of the training cells, and apply the clustering to the test cells. Before fitting, we subtract the mean token at each grid position, because the last-layer DINOv3 tokens otherwise form clusters tied to image position rather than content. We apply this to all encoders, and it barely changes the SAM and $\mu$SAM clusters. For display, one crop containing all three organelles is drawn in the same way from each test cell, and its debiased tokens are upsampled bilinearly by a factor of four and assigned to the nearest centroid (Fig.~\ref{fig:kmeans}).
\begin{figure*}[t]
  \centering
  \adjustbox{trim=0 {0.29\height} 0 0, clip, width=0.9\textwidth}{\includegraphics{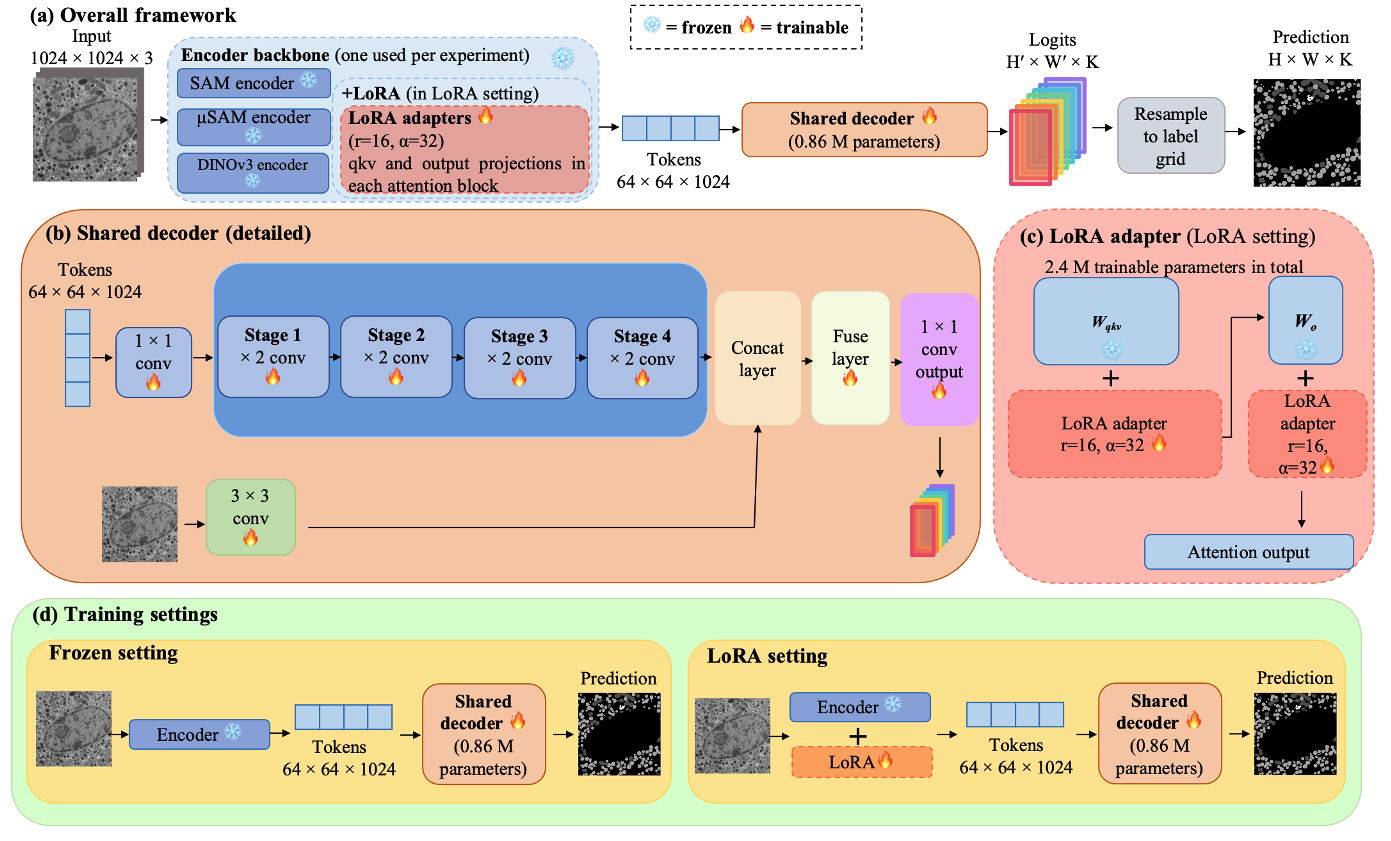}}
  \caption{Pipeline overview. (a) One encoder (SAM, $\mu$SAM or DINOv3) per experiment and a shared decoder, frozen or with LoRA. (b) Decoder, with a $3 \times 3$ convolution of the image concatenated before fusion. (c) LoRA adds low-rank updates to the frozen attention projections.}
  \label{fig:schematic}
\end{figure*}

\subsection{Decoder and low-rank adaptation}

All encoders use the same convolutional decoder with 0.86\,M parameters (Fig.~\ref{fig:schematic}b), trained from random initialization. A $1 \times 1$ convolution projects the tokens to 256 channels, and four stages, each a bilinear upsampling by a factor of two followed by two $3 \times 3$ convolutions, restore the $1024 \times 1024$ input resolution with 16 channels. To recover detail lost at the token resolution, these features are concatenated with 16 channels from a $3 \times 3$ convolution of the upsampled grayscale image and fused by a further $3 \times 3$ convolution. A final $1 \times 1$ convolution gives four class logits for BetaSeg (background, mitochondria, granules and Golgi), which are resampled to the 16\,nm label grid by $2 \times 2$ average pooling. In the frozen setting, only the decoder is trained, on tokens precomputed in half precision. In the LoRA setting, a trainable low-rank update is added to the frozen weights $W$ of the fused query--key--value projection and of the output projection in each of the 24 attention blocks, so that each of these layers computes $Wx + (\alpha/r)\,BAx$ \cite{hu2021lora}, with $r = 16$ and $\alpha = 32$ as in \cite{fuster2026vision}. The adapters add 2.4\,M trainable parameters, less than 1\% of the encoder weights, and are trained jointly with the decoder.

\subsection{Pipeline verification on Lucchi++}
\label{sec:lucchi}
Before the main study, we verify our pipeline by reproducing the frozen DINOv3 result of \cite{fuster2026vision} on Lucchi++ with our decoder. As in \cite{fuster2026vision}, a random 10\% of the training slices is held out for early stopping, and no augmentation is used. Over three seeds, each changing the held-out slices and the initialization, our pipeline reaches a test intersection over union (IoU) of $0.713 \pm 0.006$ at the native 5\,nm pixel size (80\,nm tokens), within one standard deviation of the 0.717 reported in \cite{fuster2026vision}. At the 8\,nm input used in this study (128\,nm tokens), with predictions upsampled to the native grid, the IoU is $0.693 \pm 0.003$. Using one token size for all encoders thus costs about two IoU points on this dataset.

\begin{table*}[t]
\centering
\caption{Test Dice (\%) on the two BetaSeg test cells (228 slices), without augmentation. Mean $\pm$ sample standard deviation over three seeds, best mean per column in bold. Mito., mitochondria. Gran., insulin granules.}
\label{tab:betaseg}
\setlength{\tabcolsep}{3pt}
\resizebox{\textwidth}{!}{%
\begin{tabular}{ll cccc cccc cccc}
\toprule
 & & \multicolumn{4}{c}{5\% (23 slices)} & \multicolumn{4}{c}{25\% (108 slices)} & \multicolumn{4}{c}{100\% (426 slices)} \\
\cmidrule(lr){3-6}\cmidrule(lr){7-10}\cmidrule(lr){11-14}
Setting & Model & Mito. & Gran. & Golgi & Mean & Mito. & Gran. & Golgi & Mean & Mito. & Gran. & Golgi & Mean \\
\midrule
\multirow{3}{*}{Frozen}
 & DINOv3   & 88.1\sd{0.7} & 80.0\sd{0.5} & 38.2\sd{3.9} & 68.8\sd{1.0} & 88.0\sd{1.5} & 82.5\sd{0.5} & 45.4\sd{0.7} & 72.0\sd{0.3} & 89.1\sd{1.6} & 84.5\sd{0.5} & 48.6\sd{3.0} & 74.1\sd{1.2} \\
 & SAM      & 89.2\sd{0.3} & 83.1\sd{0.8} & 35.3\sd{0.9} & 69.2\sd{0.6} & 88.6\sd{1.6} & 85.5\sd{0.5} & 44.0\sd{1.9} & 72.7\sd{0.7} & \textbf{91.5}\sd{0.5} & 87.1\sd{0.2} & 54.1\sd{6.1} & 77.6\sd{2.2} \\
 & $\mu$SAM & 89.5\sd{0.7} & 82.9\sd{0.3} & 38.8\sd{6.5} & 70.4\sd{2.3} & \textbf{91.0}\sd{1.2} & 84.9\sd{0.6} & 47.8\sd{0.8} & 74.6\sd{0.6} & 90.9\sd{0.6} & 85.7\sd{0.8} & 51.6\sd{4.0} & 76.1\sd{1.6} \\
\midrule
\multirow{3}{*}{LoRA}
 & DINOv3   & 89.3\sd{0.2} & 84.6\sd{0.3} & 49.6\sd{2.5} & 74.5\sd{0.9} & 89.7\sd{0.8} & \textbf{86.4}\sd{0.3} & \textbf{56.5}\sd{0.4} & \textbf{77.5}\sd{0.5} & 90.2\sd{1.0} & \textbf{87.5}\sd{0.9} & \textbf{60.5}\sd{1.0} & \textbf{79.4}\sd{0.8} \\
 & SAM      & 88.6\sd{0.4} & 83.8\sd{0.1} & 40.1\sd{1.3} & 70.8\sd{0.4} & 88.6\sd{1.4} & 85.9\sd{0.6} & 52.1\sd{0.9} & 75.6\sd{0.0} & 89.8\sd{0.6} & \textbf{87.5}\sd{0.6} & 56.5\sd{7.8} & 77.9\sd{2.6} \\
 & $\mu$SAM & 89.6\sd{0.5} & 83.1\sd{0.3} & 43.1\sd{0.4} & 72.0\sd{0.0} & 90.7\sd{0.7} & 85.4\sd{0.2} & 53.0\sd{1.2} & 76.4\sd{0.6} & 90.8\sd{1.7} & 87.1\sd{0.7} & 60.1\sd{0.5} & 79.3\sd{0.8} \\
\midrule
Scratch & nnU-Net & \textbf{90.1}\sd{0.8} & \textbf{85.2}\sd{1.8} & \textbf{49.8}\sd{9.8} & \textbf{75.0}\sd{4.1} & 90.5\sd{0.2} & 85.8\sd{0.7} & 53.6\sd{3.8} & 76.6\sd{1.6} & 90.6\sd{0.1} & 86.3\sd{0.0} & 56.3\sd{0.2} & 77.8\sd{0.0} \\
\bottomrule
\end{tabular}}
\end{table*}

\subsection{Annotation budgets and training}

The training pool consists of every eighth slice of the four training cells, so that sampled slices are 128\,nm apart. From each slice we take one $512 \times 512$ crop centered on the annotated cell and keep it if at least 25\% of the crop lies inside the cell, which gives 426 crops, one per slice. From this pool we draw nested subsets with 5, 25 and 100\% of the crops (23, 108 and 426 crops). Subsets are drawn separately in each training cell, which ensures that both glucose conditions are represented, and every subset contains all three organelles. Each setting is repeated with three seeds. A seed fixes both the subset and the training randomness, and all models use identical subsets for a given seed.

All encoders are trained for 4000 iterations at every annotation budget, with a batch size of 8, AdamW (weight decay $10^{-4}$, learning rate $10^{-3}$ for the decoder and $2 \times 10^{-4}$ for the adapters) and bf16 mixed precision. The loss is the sum of cross-entropy and soft Dice, with Dice averaged over the three organelles so that the Golgi counts as much as the mitochondria. As in \cite{fuster2026vision}, the encoders are trained without data augmentation, and so is nnU-Net, so that all models see the same images. The checkpoint with the best mean Dice on 24 validation crops, evaluated every 200 iterations, is kept for testing. As a reference trained from scratch, nnU-Net v2 \cite{isensee2021nnu} is trained in its 2D configuration on the same crops for 100 epochs, ignoring pixels outside the cell, and uses its final checkpoint as in its default protocol.

\subsection{Inference and evaluation}

For testing, we use every eighth slice of the two test cells that contains at least 2000 cell pixels, 228 whole slices in total. Each slice is processed in $512 \times 512$ tiles with 50\% overlap, the tile probabilities are blended with a sine window, and each pixel is assigned to its most probable class. nnU-Net uses its own sliding-window inference on the same slices. Per organelle, we report $\mathrm{Dice} = 2\mathrm{TP}/(2\mathrm{TP}+\mathrm{FP}+\mathrm{FN})$, and for Lucchi++ $\mathrm{IoU} = \mathrm{TP}/(\mathrm{TP}+\mathrm{FP}+\mathrm{FN})$, where the pixel counts are summed over the whole test set before the ratio is taken, as in \cite{fuster2026vision}. For BetaSeg, the mean Dice averages the three organelles.

\section{Results}
\label{sec:results}

\subsection{Representations of the frozen features}

The three encoders cluster the same cells in different ways (Fig.~\ref{fig:kmeans}). SAM tokens form sharp clusters along object boundaries and around organelles, but they also follow fine image texture. $\mu$SAM tokens group dark round organelles such as mitochondria and granules, but they merge the nucleus with the cytoplasm. DINOv3 tokens form coarse regions that follow the cell layout, such as rings around the nucleus. With a second random draw of crops, these rings moved with the nucleus, indicating that they reflect context. No encoder forms a cluster that corresponds to the Golgi.

\subsection{Effect of annotation budget and LoRA adaptation}

All models segmented mitochondria well (Table~\ref{tab:betaseg}). Their Dice ranged from 88.0\% to 91.5\% across all settings, changed little with the annotation budget and changed by less than 2 points with LoRA. Granule Dice rose by 2.8 to 4.5 points from 5 to 100\% of the slices, and LoRA raised it clearly only for DINOv3. The Golgi separated the models most. Its Dice rose by 10.4 to 18.8 points from 5 to 100\% of the slices, and LoRA raised it for every encoder at every annotation budget, by 2.4 to 11.9 points. DINOv3 gained the most (11.1 to 11.9 points, vs.\ 2.4 to 8.5 for SAM and $\mu$SAM). In mean Dice, LoRA raised DINOv3 by 5.3 to 5.7 points, $\mu$SAM by 1.6 to 3.2 and SAM by 0.3 to 2.9. Among frozen encoders, $\mu$SAM was best at 5 and 25\%, whereas LoRA-adapted DINOv3 was the best encoder at every annotation budget, closely followed by LoRA-adapted $\mu$SAM at 100\%. With 5\% of the slices, LoRA-adapted DINOv3 matched frozen DINOv3 trained on all slices (74.5\% vs.\ 74.1\%).

\subsection{Comparison with nnU-Net trained from scratch}

At 5\%, the mean Dice of nnU-Net ($75.0 \pm 4.1$\%) matched that of LoRA-adapted DINOv3 ($74.5 \pm 0.9$\%), but it varied much more across seeds, mainly on the Golgi ($\pm 9.8$ vs.\ $\pm 2.5$ points). At 25 and 100\%, LoRA-adapted DINOv3 exceeded nnU-Net by 0.9 and 1.6 points in mean Dice and by 2.9 and 4.2 points on the Golgi. With 25\% of the slices, it reached the mean Dice of nnU-Net trained on all slices (77.5\% vs.\ 77.8\%). Frozen encoders stayed below nnU-Net at 5 and 25\%, and only frozen SAM matched it at 100\%.

\section{Discussion}

We set out to test whether foundation encoders reduce the annotation budget for organelle segmentation in vEM, by comparing three encoders, frozen or adapted with LoRA, with nnU-Net trained from scratch on the same slices. For Q1 (Sec. \ref{sec:intro}), the budget mattered mainly for the Golgi. Mitochondria, the target of earlier EM evaluations \cite{gonzalez2025dinosim,fuster2026vision}, were segmented well by every model from 23 slices, so comparing encoders on mitochondria alone can hide large differences on thin organelles. For Q2, LoRA helped DINOv3 most. Although pretrained only on web images, DINOv3 became the best encoder, while $\mu$SAM, the only encoder fine-tuned on EM, led among frozen encoders at small budgets but gained less from adaptation. Adaptation thus mattered more than the pretraining domain, which extends the LoRA gains on mitochondria in \cite{fuster2026vision} to small budgets, granules and the Golgi. For Q3, only the adapted DINOv3 matched or exceeded nnU-Net at every budget, and it was less sensitive to the seed at 5 and 25\%.

This study has limitations. Whether the adapted encoders keep their advantage with augmentation remains to be tested. The reference masks were generated semi-automatically \cite{muller20203d}, so Dice score measures agreement with curated masks. We used one dataset, three seeds, one backbone size, 2D encoders on 3D data and no EM-pretrained self-supervised encoder, and checkpoints were selected on a small validation set.

In conclusion, a foundation encoder reduced the annotation budget in our setting only when it was adapted, and only DINOv3 did so clearly. With 5\% of the slices, LoRA-adapted DINOv3 matched frozen DINOv3 trained on all slices and nnU-Net trained on the same slices, while varying much less across seeds. When few slices are annotated, we therefore recommend adapting the encoder rather than freezing it.

\section{Compliance with Ethical Standards}
This study used only publicly available mouse imaging data \cite{muller20203d,lucchi2011supervoxel,casser2020fast}, so ethical approval was not required.

\section{Acknowledgments}
This work was supported by the Finnish Ministry of Education and Culture's Pilot for Doctoral Programmes (Pilot project Mathematics of Sensing, Imaging and Modelling) and by the Research Council of Finland under grant 358944 (Flagship of Advanced Mathematics for Sensing, Imaging and Modeling). The authors wish to acknowledge the UEF Bioinformatics Center for computational resources. The authors have no relevant financial or non-financial interests to disclose. Claude Opus 5.5 was used to edit the grammar and improve the wording of the text in all sections except the references. The authors checked all edited text and take full responsibility for the content.

\bibliographystyle{IEEEbib}
\bibliography{strings}

\end{document}